\documentclass[11pt]{article}

\usepackage[preprint]{acl}
\usepackage{times}
\usepackage{latexsym}
\usepackage[T1]{fontenc}
\usepackage[utf8]{inputenc}
\usepackage{microtype}
\usepackage{inconsolata}
\usepackage{amsmath}
\usepackage{amssymb}
\usepackage{amsthm}
\usepackage{booktabs}
\usepackage{graphicx}
\usepackage{xcolor}
\usepackage{enumitem}
\usepackage{xspace}
\usepackage{tikz}
\usetikzlibrary{arrows.meta,calc,positioning}
\usepackage{algorithm}
\usepackage{algpseudocode}

\newtheorem{theorem}{Theorem}
\newtheorem{proposition}{Proposition}
\newtheorem{lemma}{Lemma}
\newtheorem{definition}{Definition}
\newcommand{\method}{\textup{\textsc{Splice}}\xspace}
\newcommand{\cone}{\operatorname{cone}}
\newcommand{\supp}{\operatorname{sup}}
\newcommand{\verify}{\mathsf{Verify}}
\newcommand{\accept}{\mathsf{Accept}}

\title{Errors Have Dependents, Not Successors: Dependency-Preserving Repair for Verifier-Guided LLM Reasoning}

\author{
Shiyu Xu$^{1}$,
Kaiwen Zhou$^{2}$,
Yiran Song$^{1}$,
Zixuan Ma$^{2}$,
Hongyu Zheng$^{1}$,
Yilin Feng$^{1}$\\
$^{1}$School of Computer Engineering and Science, Shanghai University\\
$^{2}$School of Information Science and Technology, ShanghaiTech University
}

\begin{document}
\maketitle

\begin{abstract}
When a verifier rejects a step of a language model's reasoning, search
methods retreat to the latest step or to the latest decision implicated in
the failure, and discard every step generated after it.  Many of those steps
do not depend on the faulty decision.  We present \method, which removes only
the faulty decision and the steps that read from it, keeps every independent
step without re-verification, and may revise any implicated decision rather
than the latest.  Decisions declare what they read, so a failed check yields
a conflict explanation at no extra verifier cost, and the culprit is chosen by
the ratio of the work its revision discards to its chance of being at fault.
We prove that, with sound explanations, every culprit rule is safe, complete,
and terminating, and that the ratio rule minimizes expected repair cost.  With
Qwen2.5-7B on four tasks with certified checks, \method reaches 73.6\% macro
accuracy, 5.9 points above conflict-directed backjumping, while using 35.9\%
fewer generated tokens and 36.5\% fewer verifier calls.  On MATH-500 and
HumanEval, splicing on a critic's suspects beats regenerating the suffix by
1.4 and 1.2 points with 30\% fewer tokens.
\end{abstract}

\section{Introduction}
\label{sec:intro}

\begin{figure*}[t]
\centering
\resizebox{\textwidth}{!}{
\definecolor{sInk}{HTML}{22223B}
\definecolor{sCore}{HTML}{E09F3E}
\definecolor{sDrop}{HTML}{9E2A2B}
\definecolor{sKeep}{HTML}{335C67}
\def\fsm{\fontsize{7}{8}\selectfont}
\begin{tikzpicture}[
  >=Latex,
  font=\sffamily,
  head/.style={anchor=west, text=sInk, font=\sffamily\small\bfseries},
  note/.style={text=sInk!80, font=\sffamily\fsm, align=center},
  dec/.style={circle, draw=sInk!70, fill=white, line width=0.6pt,
    minimum size=6.2mm, inner sep=0pt, font=\sffamily\scriptsize, text=sInk},
  keep/.style={dec, draw=sKeep, fill=sKeep!12},
  drop/.style={dec, draw=sDrop, fill=sDrop!12, text=sDrop!80!black},
  fail/.style={dec, draw=sDrop, dashed, line width=0.8pt},
  corering/.style={circle, draw=sCore, line width=1.6pt, minimum size=7.8mm, inner sep=0pt},
  arc/.style={sInk!45, line width=0.6pt, ->},
]
\def\sx{1.22}
\node[head] at (0.3,2.55) {(a) A failed check and its footprint core};
\foreach \i/\t in {1/40,2/25,3/50,4/60,5/45,6/30,7/70} {
  \node[dec] (a\i) at (\i*\sx,0) {$d_\i$};
  \node[note, anchor=north] at (\i*\sx,-0.36) {\t};
}
\node[fail] (a8) at (8*\sx,0) {$d_8$};
\node[note, anchor=north, text=sDrop!85!black] at (8*\sx,-0.36) {candidate};
\node[note, anchor=east] at (0.78,-0.52) {tokens};
\foreach \i in {2,6,8} \node[corering] at (a\i) {};
\draw[arc] ([xshift=1.2pt]a1.north) .. controls +(0,0.49) and +(0,0.49) .. ([xshift=-1.2pt]a2.north);
\draw[arc] ([xshift=1.2pt]a1.north) .. controls +(0,0.66) and +(0,0.66) .. ([xshift=-1.2pt]a3.north);
\draw[arc] ([xshift=1.2pt]a2.north) .. controls +(0,0.66) and +(0,0.66) .. ([xshift=-1.2pt]a4.north);
\draw[arc] ([xshift=1.2pt]a3.north) .. controls +(0,0.66) and +(0,0.66) .. ([xshift=-1.2pt]a5.north);
\draw[arc] ([xshift=1.2pt]a5.north) .. controls +(0,0.49) and +(0,0.49) .. ([xshift=-1.2pt]a6.north);
\draw[arc] ([xshift=1.2pt]a3.north) .. controls +(0,1.00) and +(0,1.00) .. ([xshift=-1.2pt]a7.north);
\draw[arc, sCore!90!black, line width=0.8pt] ([xshift=1.2pt]a2.north) .. controls +(0,1.34) and +(0,1.34) .. ([xshift=-1.2pt]a8.north);
\draw[arc, sCore!90!black, line width=0.8pt] ([xshift=1.2pt]a6.north) .. controls +(0,0.66) and +(0,0.66) .. ([xshift=-1.2pt]a8.north);
\node[note, anchor=west, text=sCore!70!black] at (8*\sx+0.42,0.25) {core\\$\{d_2,d_6,d_8\}$};
\node[note, anchor=west] at (0.3,2.12) {an arc $d_i\to d_j$: $d_j$ reads what $d_i$ wrote};

\node[head] at (0.3,-1.25) {(b) Two repairs of the same failure};
\node[note, anchor=west, align=left] at (0.3,-1.82) {\textbf{Backjump to the latest core member} ($d_6$)};
\foreach \i in {1,...,5} \node[keep] (b\i) at (\i*\sx,-2.45) {$d_\i$};
\foreach \i in {6,7} \node[drop] (b\i) at (\i*\sx,-2.45) {$d_\i$};
\node[note, anchor=west, align=left, text=sDrop!85!black] at (8*\sx-0.35,-2.45)
  {discards 100 tokens, including\\$d_7$, which does not read $d_6$};
\node[note, anchor=west, align=left] at (0.3,-3.12) {\textbf{\textsc{Splice}: revise the cheapest likely culprit} ($d_2$)};
\foreach \i in {1,3,5,6,7} \node[keep] (c\i) at (\i*\sx,-3.75) {$d_\i$};
\foreach \i in {2,4} \node[drop] (c\i) at (\i*\sx,-3.75) {$d_\i$};
\node[note, anchor=west, align=left, text=sKeep!90!black] at (8*\sx-0.35,-3.75)
  {discards the cone $\{d_2,d_4\}$\\(85 tokens); keeps $d_3,d_5,d_6,d_7$};

\node[head] at (13.3,2.55) {(c) Choosing the culprit};
\node[anchor=north west, inner sep=0pt] at (13.4,2.15) {\fsm
\renewcommand{\arraystretch}{1.25}%
\begin{tabular}{@{}lcccc@{}}
member & cone & $w$ & $\pi$ & $w/q$\\\hline
$d_2$ & $\{d_2,d_4\}$ & 85 & 0.55 & \textbf{100}\\
$d_6$ & $\{d_6\}$ & 30 & 0.92 & 199\\
\end{tabular}};
\node[note, anchor=north west, align=left] at (13.4,0.95)
  {$w$: tokens in the dependent cone\\$\pi$: proposer confidence\\
   $q\propto1-\pi$: chance of being at fault\\(0.85 and 0.15)\\
   revise in increasing $w/q$};
\node[note, anchor=north west, align=left] at (13.4,-1.25)
  {Every rule is safe and complete\\when cores are sound and kept\\(Theorem~\ref{thm:splice}).
   If $d_2$ is at fault,\\backjumping reaches it only\\after exhausting $d_6$.};
\draw[sKeep, fill=sKeep!12, line width=0.6pt] (7.05,-1.25) circle (0.13);
\node[note, anchor=west] at (7.22,-1.25) {kept};
\draw[sDrop, fill=sDrop!12, line width=0.6pt] (8.05,-1.25) circle (0.13);
\node[note, anchor=west] at (8.22,-1.25) {discarded};
\draw[sCore, line width=1.4pt] (9.85,-1.25) circle (0.13);
\node[note, anchor=west] at (10.02,-1.25) {core member};
\end{tikzpicture}}
\caption{\method on the toy trace of Appendix~\ref{app:example}.
\textbf{(a)}~Decisions $d_1,\dots,d_7$ have been accepted, with the tokens
each took to generate; an arc means that a decision reads what an earlier one
wrote.  The candidate $d_8$ reads $d_2$ and $d_6$ and fails its check, so its
read footprint gives the core $\{d_2,d_6,d_8\}$.  \textbf{(b)}~Backjumping to
the latest core member, $d_6$, discards $d_6$ and $d_7$, although $d_7$ reads
only $d_3$.  \method removes only the revised decision and the decisions that
read from it, its cone.  \textbf{(c)}~It revises the core member with the
smallest ratio of discarded tokens $w$ to estimated chance of fault $q$, here
$d_2$, whose cone $\{d_2,d_4\}$ holds 85 tokens; the confident $d_6$ is kept.}
\label{fig:overview}
\end{figure*}

Test-time search lets a language model propose reasoning steps and a
verifier check them: arithmetic is recomputed, a plan step is simulated, a
program is run against tests \citep{yao2023tree,besta2024graph,kambhampati2024llmmodulo}.
When a check fails, the search must decide what to undo.  Chronological
backtracking undoes the latest step, which is often innocent.
Conflict-directed backjumping does better: the verifier names the decisions
that cannot hold together, and the search returns to the latest of them
\citep{prosser1993hybrid,dechter1990enhancement}.  Both, however, truncate the
trace at the point they return to, and every step after it is thrown away.

In language-model reasoning, that discarded suffix is expensive and often
innocent.  A math solution computes several quantities that do not depend on
each other, a plan moves blocks that the faulty move never touches, and a
program defines helpers that do not call the faulty function.  Each of these
steps cost generated tokens and a verifier call, and after a backjump each must
be generated and checked again.  Truncation is a legacy of search procedures
that assign variables in a fixed order; nothing in the failure requires it.
What a faulty decision invalidates is the set of steps that read from it,
which we call its \emph{cone}, not the set of steps that happen to come after
it.

We present \method, a repair procedure built on this distinction.  Decisions
declare what they read and write, as many structured reasoning formats
already do.  When a check fails, the decisions it read form a conflict
explanation, a \emph{core}, at no extra verifier cost.  \method then picks one
core member to revise, removes that member's cone, keeps every other step
with its verdict, and continues generating (Figure~\ref{fig:overview}).
Because it no longer has to return to the latest member, it can revise the
member whose revision is cheapest relative to its chance of being wrong.

With Qwen2.5-7B-Instruct on arithmetic word problems, the 24 Game,
Blocksworld, and class-level code, \method reaches 73.6\% macro accuracy
under a fixed budget, 5.9 points above conflict-directed backjumping, with
35.9\% fewer generated tokens and 36.5\% fewer verifier calls.  Each repair
discards 42.5\% fewer tokens than a backjump, and the ratio rule adds 2.4 points
over revising the latest member.  On MATH-500 and HumanEval, where checks
cannot certify cores, splicing on a critic's suspects improves on
regenerating the suffix by 1.4 and 1.2 points with 30\% fewer tokens.

Our contributions are:
\begin{itemize}[leftmargin=*,nosep]
  \item \textbf{Cone-only repair.}  A failure removes the revised decision and
  its dependents only; we prove that every retained decision keeps its check
  verdict, so retained work is neither regenerated nor re-verified.
  \item \textbf{Free culprit choice.}  We prove that when cores are sound and
  kept, search is safe, terminates, and is complete for \emph{every} rule that
  picks which core member to revise, and we give a ratio rule that minimizes
  the expected repair cost when one member is at fault.
  \item \textbf{Footprint cores.}  Under a locality contract, a failed check
  and the decisions it read form a sound core, so cores need no deletion-based
  minimization calls.
  \item \textbf{Repair without certificates.}  On tasks whose verifiers cannot
  certify cores, \method splices on suspects named by a critic, keeping
  independent work without pruning any branch.
\end{itemize}

\section{Preliminaries}
\label{sec:prelim}

\paragraph{Decisions and slots.}
An instance $x$ has a finite set of \emph{slots}, such as named quantities,
intermediate results, lemmas, or function definitions, and each slot $v$ has a
finite domain $D_v$.  A decision $d$ assigns a value $\mathit{val}(d)\in D_v$ to
its slot $v=\mathit{slot}(d)$ and declares the slots $R(d)$ it reads.  A state
$s=(d_1,\dots,d_t)$ is a sequence of decisions that assign distinct slots, and
a state is complete when every slot is assigned.  The key of a decision is
$\kappa(d)=(\mathit{slot}(d),\mathit{val}(d))$, and $K(s)$ is the set of keys of
$s$.  Each slot is written once; tasks whose decisions overwrite shared state
are discussed in Section~\ref{sec:general}.

\paragraph{Supports and cones.}
In state $s$, the supports of $d$ are the decisions that assign the slots it
reads, $\supp_s(d)=\{d'\in s:\mathit{slot}(d')\in R(d)\}$.  The cone of $d$ is the
smallest set that contains $d$ and every decision of $s$ with a support in the
cone; it is $d$ together with everything that transitively reads from $d$.

\paragraph{Verifier.}
For a candidate $d$ at state $s$, $\verify(x,s\oplus d)$ returns
$\mathsf{pass}$, $\mathsf{fail}$, or $\mathsf{unknown}$, and a final check
$\accept(x,s)$ judges a complete state.  Neither may use reference answers.  We
assume a locality contract:

\begin{definition}[Locality]
\label{def:local}
The verdict of $\verify(x,s\oplus d)$ is determined by $\kappa(d)$ and the keys
of $\supp_{s\oplus d}(d)$.
\end{definition}

\noindent
An arithmetic check of $c=a+b$ reads $a$ and $b$, a type check of a call reads
the callee's signature, and a precondition check of an operation reads the
quantities it consumes.  We also assume that the verifier never fails a
decision of a valid complete state and that $\accept$ accepts exactly the valid
complete states $\mathcal S^\star(x)$.

\paragraph{Cores.}
A set of keys $C$ is a \emph{sound core} if no valid complete state contains
it: $C\nsubseteq K(\sigma)$ for every $\sigma\in\mathcal S^\star(x)$.  A search
that caches sound cores may skip every candidate state that contains one,
without calling the verifier.

\section{\method}
\label{sec:method}

\subsection{Footprint Cores}
\label{sec:footprint}

When the check of a candidate $d$ fails at state $s$, \method takes as core the
candidate and the decisions it read,
\begin{equation}
  C(d)=\{\kappa(d)\}\cup\{\kappa(d'):d'\in\supp_{s\oplus d}(d)\}.
  \label{eq:footprint}
\end{equation}
By locality, this core is sound (Proposition~\ref{prop:footprint}), so it can
be cached immediately.  A verifier that reports which reads violated the
check, such as the two operands of a wrong sum, can return a smaller core; a
verifier without that information still costs no extra calls, whereas
deletion-based minimization costs one call per removed member.  Appendix~\ref{app:tasks}
lists the footprints of the tasks we consider.

\subsection{Cone-Only Repair}
\label{sec:splice}

The \emph{culprit set} of a core $C$ at state $s$ is the set of decisions of $s$
whose keys lie in $C$, $M=\{d'\in s:\kappa(d')\in C\}$; the failed candidate
itself is simply rejected.  If $M$ is empty, the candidate fails on its own,
and \method moves on to the next candidate.  Otherwise it picks a culprit $c\in M$
and \emph{splices} it out:
\begin{equation}
  s'=s\setminus\cone_s(c),
\end{equation}
keeping the remaining decisions in their order.  The slots of the cone become
unassigned, and generation resumes at the next unassigned slot.  No retained
decision reads a slot of the cone, since a decision that does belongs to the
cone, so every retained decision keeps its supports, and by locality its
verdict (Lemma~\ref{lem:retain}).  \method therefore neither regenerates nor
re-verifies retained work.

\paragraph{Exhaustion.}
When every value of the next slot $v$ is rejected, by a failed check or by a
cached core, \method combines the cores that rejected them,
\begin{equation}
  C_{\mathrm{exh}}=\bigcup_{a\in D_v}\bigl(C_a\setminus\{(v,a)\}\bigr),
  \label{eq:exhaust}
\end{equation}
which is again sound, and treats it as a failure at the current state.  An empty
$C_{\mathrm{exh}}$ proves that the instance has no solution.  A complete state
rejected by $\accept$ yields its full key set as a core, which is sound because a
complete state is determined by its keys.

\paragraph{Prompting.}
The proposer emits one decision at a time as a record with the slot, the value,
and the slots it reads, and the controller owns the state, the cores, and the
ledger of tried values.  After a splice, the prompt shows the retained
decisions and the cached cores that mention slots still to be filled
(Appendix~\ref{app:prompt}).

\begin{algorithm}[t]
\caption{\method}
\label{alg:splice}
\small
\begin{algorithmic}[1]
\State $s\gets(\,)$; $\mathcal N\gets\emptyset$ \Comment{state, cached cores}
\While{budget remains}
  \If{$s$ is complete}
    \If{$\accept(x,s)$} \Return $s$ \EndIf
    \State $C\gets K(s)$; \textbf{goto} \textsc{Repair}
  \EndIf
  \State $v\gets$ next unassigned slot
  \State $d\gets$ next untried value of $v$ with $s\oplus d$ free of $\mathcal N$
  \If{no such $d$}
    \State $C\gets C_{\mathrm{exh}}$ (Eq.~\ref{eq:exhaust}); \textbf{if} $C=\emptyset$ \Return \textsc{Unsat}
  \ElsIf{$\verify(x,s\oplus d)=\mathsf{fail}$}
    \State $C\gets C(d)$ (Eq.~\ref{eq:footprint})
  \Else
    \State $s\gets s\oplus d$; \textbf{continue}
  \EndIf
  \State \textsc{Repair}: add $C$ to $\mathcal N$, removing its supersets
  \State $M\gets\{d'\in s:\kappa(d')\in C\}$
  \If{$M\neq\emptyset$}
    \State $c\gets\arg\min_{m\in M} w(m)/q(m)$ \Comment{Sec.~\ref{sec:culprit}}
    \State $s\gets s\setminus\cone_s(c)$
  \EndIf
\EndWhile
\State \Return \textsc{BudgetExceeded}
\end{algorithmic}
\end{algorithm}

\subsection{Choosing the Culprit}
\label{sec:culprit}

Any member of the culprit set may be revised, and the choice matters.  Revising
$m$ discards the work in its cone,
\begin{equation}
  w(m)=\sum_{d'\in\cone_s(m)}\mathit{tok}(d'),
\end{equation}
where $\mathit{tok}$ counts generated tokens, and it resolves the conflict
only if $m$ is at fault.  \method estimates the chance of fault from the
proposer's confidence $\pi(m)$, the normalized probability of $m$'s value among
the candidates sampled for its slot after temperature calibration on a
development split, as $q(m)\propto1-\pi(m)$ over $M$, and
revises the member with the smallest ratio $w(m)/q(m)$.
Proposition~\ref{prop:order} shows that this ratio order minimizes the
expected repair cost when one member is at fault.  Revising the latest member,
as backjumping does, is one fixed rule among those covered by
Theorem~\ref{thm:splice}.  When the confidence estimate is wrong, the failure
recurs with a new core, and the search moves on to another member.

\subsection{Repair without Certificates}
\label{sec:soft}

Some tasks have checks that cannot certify a core: a final numeric answer that
fails a self-consistency check, or a test failure whose cause the test does
not localize.  \method then asks a critic, such as a process reward model or a
self-critique prompt \citep{lightman2024verify,gou2024critic}, to name suspect
decisions, and uses them as the culprit set without caching a core.  Splicing
on suspects still keeps the work outside the suspect's cone, and since nothing
is pruned, no valid solution is ever excluded; a ledger of rejected complete
states and the budget bound the search.  Suspect-driven repair forgoes the
completeness guarantee, which rests on sound cores.

\subsection{Shared State}
\label{sec:general}

In a sequential plan, a move overwrites the position of a block that later
moves read, so slots are written more than once.  \method then defines the
supports of a decision as the latest earlier writers of what it reads, and
keys that include the keys of the supports, recursively.  Splicing a cone still
leaves every retained decision with the same supports, because a decision
whose latest writer is removed belongs to the cone, and new decisions are
appended after the retained ones.  Footprint cores remain sound, and retained
decisions keep their verdicts.  Exhaustion cores, however, need a fixed set of
slots; without one, \method falls back to chronological retreat on exhaustion,
which keeps safety and termination but not completeness
(Appendix~\ref{app:proofs}).

\section{Analysis}
\label{sec:analysis}

\paragraph{Sound cores without minimization.}
The first two results justify caching footprint cores and keeping retained
decisions.

\begin{proposition}[Footprint cores]
\label{prop:footprint}
Under locality, if $\verify(x,s\oplus d)=\mathsf{fail}$, then $C(d)$ is a sound
core.
\end{proposition}

\noindent\textit{Proof.}
Suppose a valid complete state $\sigma$ contains $C(d)$.  Then $\sigma$
assigns $\mathit{slot}(d)$ the value of $d$ and each slot of $R(d)$ the value it
has in $s$, so the decision of $\sigma$ for that slot has the same key and the
same support keys as $d$.  By locality, its check fails in $\sigma$, which
contradicts the assumption that the verifier never fails a decision of a valid
complete state.\hfill$\square$

\begin{lemma}[Retained verdicts]
\label{lem:retain}
For every culprit $c$ and every $d\in s\setminus\cone_s(c)$,
$\supp_{s'}(d)=\supp_s(d)$; hence the verdict of $d$ is unchanged, and
$K(s')=K(s)\setminus\kappa(\cone_s(c))$.
\end{lemma}

\noindent\textit{Proof.}
If a support of $d$ were in the cone, $d$ would be in the cone by definition.
So every support of $d$ is retained, with its key, and locality gives the same
verdict.  Slots are written once, so removing the cone removes exactly its
keys.\hfill$\square$

\begin{table*}[t]
\centering
\small
\setlength{\tabcolsep}{4pt}
\begin{tabular}{@{}lccccc ccc@{}}
\toprule
& \multicolumn{5}{c}{Accuracy (\%)} & \multicolumn{3}{c}{Cost per problem} \\
\cmidrule(lr){2-6}\cmidrule(l){7-9}
Method & Arithmetic & 24 Game & Blocksworld & ClassEval & Macro & Generated & Verifier calls & Input \\
\midrule
Chronological repair & 82.4 & 68.7 & 55.8 & 48.2 & 63.8 & 13.55K & 47.8 & 96K \\
Conflict backjumping & 85.6 & 73.4 & 60.1 & 51.5 & 67.7 & 11.60K & 40.3 & 82K \\
Cone repair, latest culprit & 88.1 & 77.2 & 64.5 & 55.0 & 71.2 & 8.58K & 29.1 & 65K \\
\method, ratio culprit & \textbf{89.5} & \textbf{80.4} & \textbf{67.1} & \textbf{57.3} & \textbf{73.6} & \textbf{7.43K} & \textbf{25.6} & \textbf{61K} \\
\midrule
Oracle culprit & 91.2 & 83.5 & 70.4 & 59.8 & 76.2 & 6.28K & 22.8 & 54K \\
\bottomrule
\end{tabular}
\caption{Certified tasks with Qwen2.5-7B-Instruct under a budget of 32K
generated tokens and 128 verifier calls per problem, averaged over three
seeds.  Cost columns give generated tokens, verifier calls, and cumulative
input tokens per problem.  The oracle culprit is defined by counterfactual
completion (Section~\ref{sec:setup}); bold marks the best non-oracle method.}
\label{tab:main}
\end{table*}

\paragraph{Free culprit choice.}
The central result is that the choice of culprit affects only cost, not
correctness.

\begin{theorem}[Safety, termination, completeness]
\label{thm:splice}
Assume locality, a verifier that never fails a decision of a valid complete
state, an exact $\accept$, finite slots and domains, a proposer that eventually
enumerates the domain of every slot it is asked about, and no budget limit.
Then for every culprit rule, \method never prunes a valid complete state,
terminates, and returns a valid complete state if and only if one exists.
\end{theorem}

\noindent\textit{Proof sketch.}
Every cached core is sound, by Proposition~\ref{prop:footprint}, by the
exhaustion argument, or because a rejected complete state is determined by
its keys, so pruning never excludes a valid state.  The state never contains a
cached core, and each failure produces a core contained in the current state,
so the new core contains no cached core and differs from every core cached
before; since there are finitely many sets of keys, failures are finite.
Between failures, each passing check assigns one more slot, so the search
terminates.  It stops only with an accepted state or an empty exhaustion
core, and a sound empty core means that no valid state exists.  The full proof
is in Appendix~\ref{app:proofs}.\hfill$\square$

\noindent
Termination does not depend on the order in which culprits are chosen, which
is what frees \method from returning to the latest member.  The bound on the
number of failures is the number of distinct cores, exponential in the worst
case, as for any complete search with learning.

\paragraph{Which culprit to revise.}
The ratio rule follows from a classical result on ordering tests.

\begin{proposition}[Culprit order]
\label{prop:order}
Suppose exactly one member of $M$ is at fault, member $m$ with probability
$q(m)$, and revising $m$ costs $w(m)$ and resolves the conflict exactly when $m$
is at fault.  Revising members one at a time until the conflict is resolved
has minimal expected cost when they are revised in increasing order of
$w(m)/q(m)$.
\end{proposition}

\noindent\textit{Proof.}
For an order $m_1,m_2,\dots$, the expected cost is
$\sum_i w(m_i)\Pr[\text{no } m_j \text{ with } j<i \text{ is at fault}]
=\sum_i w(m_i)\bigl(1-\sum_{j<i}q(m_j)\bigr)$.  Swapping adjacent members $m_i$
and $m_{i+1}$ changes this sum by $w(m_i)q(m_{i+1})-w(m_{i+1})q(m_i)$, which is
negative exactly when $w(m_{i+1})/q(m_{i+1})<w(m_i)/q(m_i)$.  An order with no
improving swap is sorted by the ratio, as in optimal satisficing search
\citep{simon1975optimal}.\hfill$\square$

\noindent
In Figure~\ref{fig:overview}, the ratios are $100$ for $d_2$ and $199$ for
$d_6$, so \method revises $d_2$, while backjumping revises $d_6$ and, if $d_2$
is at fault, reaches $d_2$ only after exhausting the values of $d_6$.

\paragraph{What splicing saves.}
Let a failure occur at depth $t$ with culprit $c$ at position $j$.  Backjumping
to $c$ discards the $t-j+1$ decisions from $c$ on, and \method discards the
$|\cone_s(c)|$ of them that read from $c$, transitively.  The saving is the
number of decisions after $c$ that are independent of it, together with their
tokens and verifier calls, and it is zero exactly when every later decision
depends on $c$, as in a trace where each step reads its predecessor.  \method
therefore never discards more than backjumping to the same culprit, and the
two coincide on chain-structured traces.

\section{Experiments}
\label{sec:experiments}

\begin{figure}[t]
\centering
\includegraphics[width=\columnwidth]{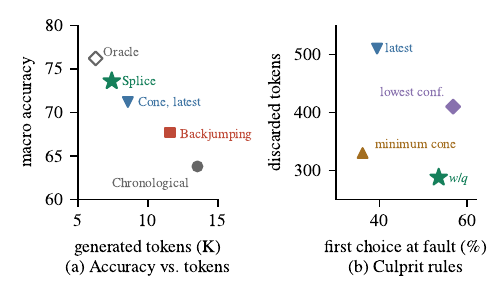}
\caption{(a)~Macro accuracy against generated tokens per problem on the
certified tasks.  (b)~Culprit rules: share of first choices that are at fault
against tokens discarded per resolved conflict.}
\label{fig:cost}
\end{figure}

\subsection{Setup}
\label{sec:setup}

\paragraph{Models and budgets.}
Qwen2.5-7B-Instruct \citep{yang2024qwen25} proposes decisions, and
Qwen2.5-14B-Instruct serves as the critic for repair without certificates; each
runs on its own A100-80GB GPU.  The proposer samples four candidates per slot
at temperature 0.7 and top-$p$ 0.95.  Every problem has a budget of 32K
generated tokens and 128 verifier calls, and results are means over three
sampling seeds.  The fault estimates $q$ are temperature-calibrated on a
development split.

\paragraph{Tasks.}
The certified tasks have verifiers that return footprint cores.
\emph{Arithmetic} is GSM8K-Struct, a task we derive from 500 GSM8K problems
\citep{cobbe2021gsm8k} by converting each problem into a machine-readable
specification of quantity slots and constraints, checked with exact
arithmetic.  A complete solution is accepted only if every required quantity
is assigned, every equation satisfies the formal constraints, units and
declared dependencies are valid, and the requested target is derived; no
reference answer is consulted.  \emph{24 Game} has 1,000 solvable instances
filtered from the collection in the Tree of Thoughts repository
\citep{yao2023tree}; we record the filter and the instance indices.
\emph{Blocksworld} has 500 PlanBench problems \citep{valmeekam2023planbench},
the shared-state case of Section~\ref{sec:general}.  \emph{ClassEval}
\citep{du2023classeval} asks for classes whose methods are the slots, with
reads given by static and dynamic call dependencies and checks by unit tests.
Appendix~\ref{app:tasks} gives the footprints.  The tasks
without certified cores are MATH-500 \citep{lightman2024verify} and HumanEval
\citep{chen2021codex}, scored by pass@1.

\paragraph{Methods.}
All certified-task methods use the same proposer, verifier, and core cache, and
differ only in repair.  \emph{Chronological repair} retreats one decision at a
time.  \emph{Conflict backjumping} returns to the latest core member and
truncates the trace there \citep{prosser1993hybrid}.  \emph{Cone repair, latest
culprit} revises the latest core member but removes only its cone, which
isolates the effect of splicing.  \method also chooses the culprit by the
ratio rule.  The \emph{oracle culprit} bounds what culprit choice can gain;
it is defined by counterfactual completion, below.  Without
certified cores, we compare direct generation, two rounds of Self-Refine
\citep{madaan2023selfrefine}, and a critic whose suspect is repaired by
regenerating everything after it, with \method splicing on the same critic's
suspects and with oracle suspects.

\paragraph{Faulty members.}
A valid solution may decompose a problem differently from any reference, so
we do not define the faulty member by disagreement with one.  Instead, we
sample candidate values for every slot and context in advance, which fixes a
candidate lattice, and for each core member we splice it out and search the
rest of the lattice.  A member is \emph{resolving} if revising it admits an
accepted completion while keeping it admits none.  The share of first choices
at fault is computed only on cores with exactly one resolving member; cores
with several or none stay in all other results.  The oracle culprit revises the
member whose accepted completion has the lowest remaining cost.

\paragraph{Dependencies.}
On the certified tasks, reads are parsed automatically from the decision
records and compared with dependencies derived from the task: variable
references in equation syntax trees for Arithmetic, operand provenance for the
24 Game, the simulator's read and write sets for Blocksworld, and static calls
combined with instrumented dynamic calls for ClassEval.

\subsection{Main Results}
\label{sec:main}

\method is the most accurate and the cheapest of the non-oracle methods on
every certified task (Table~\ref{tab:main}).  Its macro accuracy is 73.6\%,
5.9 points above conflict backjumping and 9.8 above chronological repair, and
it uses 35.9\% fewer generated tokens, 36.5\% fewer verifier calls, and 25.6\%
fewer input tokens than backjumping.  The gains come from completing more
search within the budget, not from changing which instances can be solved
without one.  The improvement splits into two parts.  Removing only the
cone, with the culprit still the latest member, adds 3.5 points and saves 3.0K
tokens per problem; choosing the culprit by the ratio rule adds another 2.4
points and saves 1.2K more.  The oracle culprit is 2.6 points higher still, so
better fault estimates would help further (Figure~\ref{fig:cost}a).

\subsection{Work Kept by Splicing}
\label{sec:kept}

\begin{table}[t]
\centering
\small
\begin{tabular}{@{}lccc@{}}
\toprule
& \multicolumn{2}{c}{Discarded tokens} & \\
\cmidrule(lr){2-3}
Task & Backjump & Cone & Saving \\
\midrule
Arithmetic & 620 & 335 & 46.0\% \\
24 Game & 510 & 395 & 22.5\% \\
Blocksworld & 760 & 449 & 40.9\% \\
ClassEval & 1{,}100 & 539 & 51.0\% \\
\midrule
Mean & 748 & 430 & 42.5\% \\
\bottomrule
\end{tabular}
\caption{Generated tokens discarded per repair with the culprit fixed to the
latest core member: backjumping discards everything from the culprit to the end
of the trace, and cone repair discards only the culprit's cone.}
\label{tab:kept}
\end{table}

To isolate splicing, Table~\ref{tab:kept} fixes the culprit to the latest core
member and compares, for each failure, what backjumping and cone repair
discard.  Cone repair discards 42.5\% fewer tokens per repair, 430 against 748 on
average.  A repair keeps 3.7 verified
decisions on average, and 61\% of the decisions after the culprit lie outside
its cone.  The saving follows the structure of the traces, as the analysis of
Section~\ref{sec:analysis} predicts.  It is largest on ClassEval, 51.0\%,
where many methods do not call the faulty one, and smallest
on the 24 Game, 22.5\%, whose expressions are close to dependency chains, on
which cone repair approaches backjumping.

\subsection{Culprit Choice}
\label{sec:culprit-results}

\begin{table}[t]
\centering
\small
\setlength{\tabcolsep}{3pt}
\begin{tabular}{@{}lcccc@{}}
\toprule
Rule & At fault & Macro & Tokens & Discarded \\
\midrule
Latest & 39.4\% & 71.2 & 8.58K & 510 \\
Minimum cone & 36.1\% & 71.9 & 7.89K & 330 \\
Lowest confidence & \textbf{56.8\%} & 72.7 & 7.96K & 410 \\
$w/q$ & 53.5\% & \textbf{73.6} & \textbf{7.43K} & \textbf{288} \\
\midrule
Oracle & 100.0\% & 76.2 & 6.28K & 220 \\
\bottomrule
\end{tabular}
\caption{Culprit rules with cone repair: share of first choices that are
the resolving member, on cores with exactly one, macro accuracy, generated
tokens per problem, and tokens discarded per resolved conflict.}
\label{tab:culprit}
\end{table}

The ratio rule balances the two quantities it combines
(Table~\ref{tab:culprit}, Figure~\ref{fig:cost}b).  Revising the member with
the smallest cone discards the least per repair but picks a faulty member only
36.1\% of the time, less often than the latest-member rule.  Revising the least
confident member picks a faulty member most often, 56.8\% of the time, but it
often revises decisions with large cones and discards 410 tokens per resolved
conflict.  The ratio rule is at fault 53.5\% of the time and discards 288
tokens per resolved conflict, the fewest of the non-oracle rules, and it has
the highest accuracy, 73.6\%.  The oracle discards 220 tokens, so most of the
remaining gap lies in identifying the faulty member rather than in its cost.

\subsection{Tasks without Certified Cores}
\label{sec:soft-results}

\begin{table}[t]
\centering
\small
\setlength{\tabcolsep}{3pt}
\begin{tabular}{@{}lccc@{}}
\toprule
Method & MATH-500 & HumanEval & Tokens \\
\midrule
Direct generation & 74.2 & 82.9 & 1.4K \\
Self-Refine, two rounds & 75.4 & 83.5 & 4.9K \\
Critic + suffix rollback & 77.0 & 84.8 & 13.8K \\
\method, critic suspects & \textbf{78.4} & \textbf{86.0} & 9.7K \\
\midrule
Oracle suspects & 80.0 & 87.2 & 8.4K \\
\bottomrule
\end{tabular}
\caption{Tasks without certified cores: MATH-500 accuracy, HumanEval pass@1,
and generated tokens per problem.}
\label{tab:soft}
\end{table}

Without certified cores (Table~\ref{tab:soft}), splicing on the critic's
suspects reaches 78.4\% on MATH-500 and 86.0\% pass@1 on HumanEval, 1.4 and 1.2
points above regenerating everything after the critic's suspect, with 30\%
fewer generated tokens, 9.7K against 13.8K.  It also outperforms direct
generation and Self-Refine on MATH-500, by 4.2 and 3.0 points, at a higher
token cost.  The critic's suspects contain the faulty decision 71\% of the time
and are faulty 62\% of the time, and about 18\% of repairs revise a decision
that was not at fault; oracle suspects would add another 1.6 and 1.2 points.
These repairs carry no completeness or safety guarantee, since no suspect is
certified.

\subsection{Ablations}
\label{sec:ablation}

\begin{table}[t]
\centering
\small
\setlength{\tabcolsep}{3pt}
\begin{tabular}{@{}lccc@{}}
\toprule
Configuration & Macro & Tokens & Calls \\
\midrule
\method & 73.6 & 7.43K & \textbf{25.6} \\
$-$ cone repair (latest backjumping) & 67.7 & 11.60K & 40.3 \\
Ratio culprit, suffix truncation & 69.8 & 10.70K & 37.1 \\
No core caching & 71.8 & 8.90K & 33.4 \\
Re-verify retained decisions & 73.6 & 7.43K & 37.9 \\
Latest culprit & 71.2 & 8.58K & 29.1 \\
Uncalibrated $q$ & 73.0 & 7.76K & 27.0 \\
No core subsumption & 73.4 & 7.65K & 27.8 \\
Deletion-minimized cores & \textbf{73.9} & \textbf{7.20K} & 35.5 \\
\bottomrule
\end{tabular}
\caption{Ablations on the certified tasks: macro accuracy, generated tokens,
and verifier calls per problem.}
\label{tab:ablation}
\end{table}

Table~\ref{tab:ablation} removes one component at a time.  Removing cone
repair, which turns \method into latest-core backjumping, costs the most, 5.9
points and 4.2K tokens per problem.  The two halves of \method also help
separately: with suffix truncation, the ratio rule improves on the latest
member from 67.7 to 69.8, and with the latest member, cone repair improves it
from 67.7 to 71.2.  Each half adds more when the other is present, 3.8 points
for cone repair under the ratio rule and 2.4 for the ratio rule under cone
repair: under truncation, revising an earlier member discards everything
after it, so choosing a culprit other than the latest pays off fully only when
the cone alone is removed.  Without core caching, accuracy falls by 1.8 points and verifier
calls rise from 25.6 to 33.4, because conflicts are rediscovered.
Re-verifying retained decisions leaves accuracy and tokens unchanged and adds
12.3 verifier calls per problem, which is consistent with
Lemma~\ref{lem:retain}: retained decisions keep their verdicts, so checking
them again only adds cost.  Revising the latest member costs 2.4 points, uncalibrated fault
estimates cost 0.6, and keeping superseded cores in the cache costs 0.2.
Deletion-minimized cores are 0.3 points more accurate and save 0.23K tokens,
because smaller cores prune more, but they need 9.9 more verifier calls per
problem; footprint cores remain the default because they cost no calls.

\section{Related Work}
\label{sec:related}

\paragraph{Test-time search for reasoning.}
Self-consistency votes over sampled traces \citep{wang2023self}, and Tree of
Thoughts, Graph of Thoughts, RAP, and LATS search over partial reasoning
states \citep{yao2023tree,besta2024graph,hao2023rap,zhou2024lats}.  MLR
separates plan descriptors from step execution \citep{xiong2026enhancing}.
Self-backtracking trains a model to decide when and
where to backtrack \citep{yang2025selfbacktracking}, and LLM--solver pipelines
backtrack chronologically over constraint violations
\citep{stechly2025backtracking}.  EDGAR chooses among continuation, rollback, and
restart with a learned controller guided by an execution dependency graph
\citep{yang2026edgar}.  These methods decide where search goes next; \method
decides what a failure invalidates, and its guarantees hold for any culprit
choice.

\paragraph{Verification and refinement.}
Process reward models score intermediate steps
\citep{uesato2022solving,lightman2024verify}, ProcessBench evaluates whether
they locate the first error \citep{zheng2025processbench}, and Self-Refine,
Reflexion, and CRITIC revise answers from feedback
\citep{madaan2023selfrefine,shinn2023reflexion,gou2024critic}.  SWAP verifies
steps against an entailment-graph world model \citep{xiong2025deliberate}, and
LLM-Modulo frameworks pair generation with sound external checkers
\citep{kambhampati2024llmmodulo}.  \method consumes such signals: sound checkers
supply cores, and critics supply suspects for repair without certificates.

\paragraph{Backtracking and learning in classical search.}
Dependency-directed backtracking and truth maintenance record why each belief
holds and retract only what depends on a contradiction
\citep{stallman1977forward,doyle1979tms}.  Conflict-directed backjumping and
clause learning return to the latest implicated decision and cache
explanations \citep{prosser1993hybrid,dechter1990enhancement,silva1999grasp},
and dynamic backtracking erases the culprit while keeping later assignments
\citep{ginsberg1993dynamic}.  \method brings the retraction of dependents to
language-model reasoning, where retained steps save generated tokens and
verifier calls, derives explanations from declared read footprints, and uses
full learning to free the choice of culprit.

\section{Conclusion}
\label{sec:conclusion}

A verifier's failure invalidates the decisions that read from the faulty
step, not everything generated after it.  \method repairs reasoning traces on
this principle: it removes the cone of one implicated decision, keeps every
independent step with its verdict, and chooses which decision to revise by the
ratio of discarded work to the chance of fault.  Footprint cores make the
explanations free, the guarantees hold for every culprit rule, and suspects
from a critic extend the repair to tasks whose checks cannot certify cores.
On four certified tasks, \method improves macro accuracy by 5.9 points over
conflict-directed backjumping under the same budget while generating 35.9\%
fewer tokens, and on MATH-500 and HumanEval it improves on suffix
regeneration with 30\% fewer tokens.

\section*{Limitations}

\method saves work only where traces have independent steps: its saving per
repair is 22.5\% on the 24 Game, whose expressions are close to dependency
chains, against 51.0\% on ClassEval.  Its guarantees rest on a locality
contract and on correctly declared reads, which our certified tasks derive
from equations, operand provenance, simulators, and call graphs, but which
other tasks may not expose.  The ratio rule picks a faulty member on its first try
53.5\% of the time, and an oracle choice would add 2.6 points, so fault
estimation is the main remaining lever.  On tasks without certified cores,
repairs inherit the critic's errors, and shared-state tasks keep safety but
not completeness.

\bibliography{references}

\newpage
\appendix

\section{Worked Example}
\label{app:example}

This appendix recomputes Figure~\ref{fig:overview}.  Seven decisions have
been accepted, each assigning one slot, with the token counts and reads below;
the candidate $d_8$ reads $d_2$ and $d_6$.

\begin{center}
\small
\begin{tabular}{@{}lccccccc@{}}
\toprule
Decision & $d_1$ & $d_2$ & $d_3$ & $d_4$ & $d_5$ & $d_6$ & $d_7$ \\
\midrule
Tokens & 40 & 25 & 50 & 60 & 45 & 30 & 70 \\
Reads & -- & $d_1$ & $d_1$ & $d_2$ & $d_3$ & $d_5$ & $d_3$ \\
\bottomrule
\end{tabular}
\end{center}

\paragraph{Core.}
The check of $d_8$ fails, and its footprint core is
$C=\{\kappa(d_2),\kappa(d_6),\kappa(d_8)\}$ by Equation~\ref{eq:footprint}.  The
culprit set is $M=\{d_2,d_6\}$.

\paragraph{Cones.}
Only $d_4$ reads $d_2$, and nothing reads $d_4$, so
$\cone(d_2)=\{d_2,d_4\}$ with $w(d_2)=25+60=85$ tokens.  Nothing reads $d_6$, so
$\cone(d_6)=\{d_6\}$ with $w(d_6)=30$.  Backjumping to the latest member $d_6$
instead truncates the trace at position~6 and discards $d_6$ and $d_7$, 100
tokens, although $d_7$ reads only $d_3$.

\paragraph{Culprit.}
The proposer's confidences are $\pi(d_2)=0.55$ and $\pi(d_6)=0.92$, so
$q(d_2)=0.45/(0.45+0.08)=0.85$ and $q(d_6)=0.08/0.53=0.15$.  The ratios are
$85/0.85=100$ and $30/0.15=199$, and \method revises $d_2$: it removes $d_2$ and
$d_4$ and keeps $d_1,d_3,d_5,d_6,d_7$, which by Lemma~\ref{lem:retain} keep their
verdicts.  Generation resumes at the slot of $d_2$.  Had the confidences been
reversed, \method would revise $d_6$ and discard only 30 tokens, still keeping
$d_7$.

\paragraph{If $d_2$ is at fault.}
Backjumping revises $d_6$ first.  Each new value of $d_6$ that passes its own
check meets the same failure at $d_8$, with a core that again contains
$\kappa(d_2)$, until the values of $d_6$ are exhausted and the exhaustion core
of Equation~\ref{eq:exhaust} sends the search to $d_2$.  \method reaches $d_2$
first under the confidences above.

\section{Task Footprints}
\label{app:tasks}

Footprints come from the structure each task already has; the proposer
declares them in its decision records, and the controller checks that every
declared read refers to an assigned slot.

\paragraph{Arithmetic word problems.}
In GSM8K-Struct, each problem comes with a machine-readable specification of
its quantities, the constraints the problem states, and the target quantity.
Slots are named quantities.  A decision defines one quantity by an equation
over others, which it reads, and the check recomputes the equation with exact
arithmetic and tests the constraints and units that mention it.  A failed
check yields the core of the defined quantity and its operands.  Arithmetic
consistency alone could accept a self-consistent solution to the wrong
problem, so the final check also requires that every required quantity is
assigned, that every equation satisfies the specification, that units and
declared dependencies are valid, and that the target is derived.

\paragraph{Arithmetic games.}
In the 24 Game, slots are the results of the three operations, and each
operation reads the two numbers it consumes, which are original cards or
earlier results.  The check verifies the arithmetic and that each number is
consumed once, and an exhaustive solver can certify that a set of remaining
numbers cannot reach the target, which yields a core of the decisions that
produced them.

\paragraph{Planning.}
In Blocksworld, a move reads the positions of the blocks it touches and the
clearness of its source and target, and writes new positions.  Positions are
overwritten, so this is the shared-state case of Section~\ref{sec:general}:
supports are the latest moves that wrote what a move reads, and the
precondition check yields a core of the move and those writers.

\paragraph{Class-level code.}
In ClassEval, slots are the methods of a class.  A method reads the methods
and fields it uses, found from static calls and from calls recorded by
instrumentation, and the check runs the unit tests that exercise it.  A
failing test yields the core of the tested method and the methods on its
recorded call path; a failure whose path cannot be recorded returns
$\mathsf{unknown}$.

\section{Decision Records and Prompts}
\label{app:prompt}

\paragraph{Decision record.}
The proposer returns one decision per call as a JSON record:
\begin{center}
\small
\begin{tabular}{@{}ll@{}}
\toprule
Field & Content \\
\midrule
\texttt{slot} & name of the slot it assigns \\
\texttt{value} & canonical value, such as an equation \\
\texttt{reads} & names of the slots it reads \\
\texttt{note} & optional prose, never checked \\
\bottomrule
\end{tabular}
\end{center}
The controller rejects a record whose \texttt{reads} name an unassigned slot,
canonicalizes numbers and commutative expressions before forming the key, and
computes cones from the \texttt{reads} fields of the current state.  Token counts
for $w(m)$ are the generated tokens of each record, including retries that
produced it.

\paragraph{Prompt after a repair.}
The prompt lists the retained decisions in their order, names the unassigned
slots, and appends the cached cores that mention an unassigned slot, each as
the set of slot values that cannot hold together.  It does not include the
removed decisions or the history of failures, so its length is bounded by the
number of slots and relevant cores rather than by the number of repairs.

\paragraph{Confidence.}
The proposer samples several candidate values for a slot in one call, and
$\pi(m)$ is the normalized sequence probability of $m$'s value among those
candidates.  A slot filled from a single sample receives the length-normalized
probability of that sample.  The critic used for repair without certificates
receives the same record view and returns the slots it suspects, which form the
culprit set.

\section{Proofs}
\label{app:proofs}

\paragraph{Soundness of exhaustion cores.}
Let every value $a\in D_v$ of slot $v$ be rejected at state $s$ by a sound core
$C_a$, either from a failed check, with $C_a\subseteq K(s\oplus a)$, or from a
cached core contained in $K(s\oplus a)$.  In either case
$C_a\setminus\{(v,a)\}\subseteq K(s)$, since $K(s)$ contains no cached core.
Suppose a valid complete state $\sigma$ contains $C_{\mathrm{exh}}$.  It assigns
$v$ some value $a\in D_v$, so $\sigma$ contains $(v,a)$ and
$C_a\setminus\{(v,a)\}\subseteq C_{\mathrm{exh}}$, hence all of $C_a$, which
contradicts the soundness of $C_a$.  The proposer's enumeration of $D_v$ is what
makes the union range over every value.

\paragraph{Proof of Theorem~\ref{thm:splice}.}
\emph{Safety.}  Cached cores come from failed checks, which are sound by
Proposition~\ref{prop:footprint}; from exhaustion, sound by the argument above;
or from complete states rejected by the exact $\accept$, whose full key sets are
sound because a complete state is determined by its keys.  A candidate is
skipped only if it contains a cached core, so no valid complete state is ever
excluded.

\emph{Invariant.}  The state contains no cached core.  This holds initially.
A passing candidate was checked against the cache before it was added.  When a
core $C$ is cached, \method removes the cone of a member $c$ of the culprit set,
so the new state lacks $\kappa(c)\in C$ and, being a subset of the old state,
contains no earlier core either.  When the culprit set is empty, the core
contains only the rejected candidate's key, and the state is unchanged.

\emph{Termination.}  Every new core is a subset of the keys of a state that
contains no cached core, together with at most the key of a candidate that
passed the cache test, so it contains no cached core.  A core is removed from
the cache only when a subset of it is added, so every core ever cached has a
subset in the current cache, and a new core, which contains no cached core,
differs from all of them.  The number of failures is therefore at most the
number of sets of keys, which is finite.  Between two failures, every iteration
either assigns a new slot or rejects a candidate value by the cache, and there
are finitely many slots and values, so the search terminates.

\emph{Completeness.}  The search stops with an accepted, hence valid,
complete state, or with an empty exhaustion core, which is sound and therefore
shows that $\mathcal S^\star(x)$ is empty.  If a valid state exists, the second
outcome is impossible.\hfill$\square$

\paragraph{Shared state.}
With overwritten state, supports are latest writers and keys include the keys
of the supports recursively.  If a retained decision's latest writer of some
read were in the removed cone, the decision would belong to the cone, so
retained decisions keep their supports and keys, and new decisions are
appended after them; Lemma~\ref{lem:retain} and Proposition~\ref{prop:footprint}
carry over with these keys.  A valid complete state may, however, contain the
keys of an exhaustion core while assigning the exhausted decision in a
different position, so exhaustion cores are not certified, and \method falls
back to removing the latest decision and recording the rejected state in a
ledger.  Safety holds because only footprint cores and rejected complete states
are cached, and termination holds because the ledger and the cache both grow
monotonically over the finitely many states of bounded length.

\end{document}